\PassOptionsToPackage{table}{xcolor}
\PassOptionsToPackage{nameinlink,noabbrev,capitalize}{cleveref}
\documentclass[]{FudanCVL}

\usepackage{silence}
\usepackage[utf8]{inputenc}
\usepackage{amsmath,amssymb,amsfonts}
\usepackage{pifont}
\usepackage[misc]{ifsym}
\DeclareRobustCommand{\corresponding}{\text{\normalfont\Letter}}
\usepackage{xspace}
\usepackage{booktabs}
\definecolor{tabhead}{HTML}{E4EBF3}
\definecolor{tabstripe}{HTML}{F6F8FB}
\usepackage{colortbl}
\usepackage{multirow}
\usepackage{makecell}
\usepackage{environ}
\newcommand{\dblrule}{\Xhline{0.4pt}\noalign{\vskip1.5pt}\Xhline{0.4pt}}
\newcommand{\hdrow}{\rowcolor{tabhead}[\dimexpr\tabcolsep-.15pt][\dimexpr\tabcolsep+.15pt]\global\rownum=0\relax}
\makeatletter
\newcommand{\stripes}{\rowcolors{1}{}{tabstripe}%
  \def\@evenrowcolor{\gdef\CT@row@color{\CT@color{tabstripe}\@tempdimb\dimexpr\col@sep-.15pt\relax\@tempdimc\dimexpr\col@sep+.15pt\relax}}}
\makeatother
\AtBeginEnvironment{table}{\stripes}
\AtBeginEnvironment{table*}{\stripes}
\renewcommand{\toprule}{\Xhline{0.8pt}}
\renewcommand{\midrule}{\Xhline{0.5pt}}
\renewcommand{\bottomrule}{\Xhline{0.8pt}}
\RenewExpandableDocumentCommand{\cmidrule}{d() m}{\Xcline{#2}{0.4pt}}
\makeatletter
\newdimen\ft@ta \newdimen\ft@tb \newdimen\ft@wa \newdimen\ft@wb \newdimen\ft@t
\NewEnviron{fittab}[2]{%
  \def\ft@measure##1{\setbox0=\hbox{\setlength{\tabcolsep}{##1}\begin{tabular}{#2}\BODY\end{tabular}}}%
  \ft@ta=0pt \ft@measure{\ft@ta}\ft@wa=\wd0
  \ft@tb=4pt \ft@measure{\ft@tb}\ft@wb=\wd0
  \@tempcnta=0
  \loop
    \ifdim\ft@wb=\ft@wa \ft@t=\ft@tb \else
      \ft@t=\dimexpr\ft@tb+(#1-\ft@wb)*\numexpr\dimexpr\ft@tb-\ft@ta\relax\relax/\numexpr\dimexpr\ft@wb-\ft@wa\relax\relax\relax
    \fi
    \ifdim\ft@t<.5pt \ft@t=.5pt \fi
    \ft@ta=\ft@tb \ft@wa=\ft@wb \ft@tb=\ft@t \ft@measure{\ft@tb}\ft@wb=\wd0
    \advance\@tempcnta 1
  \ifnum\@tempcnta<6 \repeat
  \setlength{\tabcolsep}{\ft@tb}%
  \begin{tabular}{#2}\BODY\end{tabular}}
\makeatother

\newcommand{\numModels}{11\xspace}
\newcommand{\numModelsWord}{eleven\xspace}
\newcommand{\numFamiliesWord}{eight\xspace}
\newcommand{\numFullModelsWord}{four\xspace}

\newcommand{\numTotalLevels}{100\xspace}
\newcommand{\numTiersWord}{five\xspace}
\newcommand{\numMainLevels}{80\xspace}
\newcommand{\numBasicLevels}{20\xspace}
\newcommand{\numLevelsPerTier}{20\xspace}

\newcommand{\numRobotToolsWord}{six\xspace}

\hypersetup{
  pdftitle={RoboEscape: Generating Verifiable Escape Rooms for Long-Horizon Robot-Use Agents},
  pdfauthor={Kaining Ying, Lihong Lin, Haonan Han, Zhiquan Wu, Junyan He, Chen Xin, Guanglu Wan, Jie Hu, Henghui Ding}
}

\crefname{section}{Section}{Sections}
\crefname{table}{Table}{Tables}
\crefname{figure}{Figure}{Figures}
\makeatletter
\def\fps@figure{!t}
\def\fps@table{!t}
\makeatother
\newcommand{\num}[2]{\makebox[#1][r]{#2}}

\title{\vspace{-1pt}{\fontsize{19pt}{22.5pt}\selectfont RoboEscape: Generating Verifiable Escape Rooms for Long-Horizon Robot-Use Agents}}

\author[1]{Kaining Ying}
\author[1]{Lihong Lin}
\author[2]{Haonan Han}
\author[1]{Zhiquan Wu}
\author[3]{Junyan He}
\author[3]{Chen Xin}
\authornl[3]{Guanglu Wan}
\author[3]{Jie Hu}
\author[1,\corresponding]{Henghui Ding}

\affiliation[1]{Fudan University}
\affiliation[2]{Tsinghua University}
\affiliation[3]{Meituan}
\contribution[\corresponding]{Corresponding author}

\abstract{Evaluating robot-use agents on long-horizon tasks requires diverse physical environments with verifiable solutions and outcomes. We introduce \textbf{RoboEscape}, a framework for generating verifiable escape rooms for robot-use agents. To escape, an agent must explore rooms, discover and combine clues, operate physical mechanisms, and avoid irreversible mistakes. RoboEscape generates candidate levels by composing reusable mechanisms and validates them through symbolic planning and physical execution in Isaac Sim. The symbolic representation also enables automatic progress measurement and failure analysis. We evaluate \numModels models over 560 scored attempts, with all models tested on \numBasicLevels single-room levels and \numFullModelsWord on the full set of \numTotalLevels levels across \numTiersWord difficulty tiers. The best observed escape rates are 60\% on single-room levels and 18.8\% on multi-room levels, revealing substantial challenges in long-horizon reasoning and physical interaction.
}

\metadata[Homepage]{\url{https://FudanCVL.github.io/robotics/roboescape/}}
\metadata[Code]{\url{https://github.com/FudanCVL/roboescape}}
\metadata[Hugging Face]{\url{https://huggingface.co/FudanCVL/roboescape}}
\metadata[Email]{\email{hujie39@meituan.com}, \email{henghui.ding@gmail.com}}

\begin{document}

\maketitle

\begin{figure}[h]
\centering
\includegraphics[width=\textwidth]{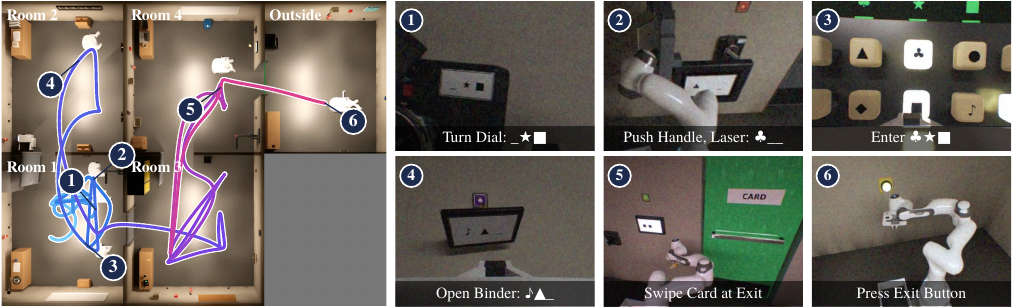}
\caption{\textbf{An Escape Episode in RoboEscape.} A physically verified escape room requires an agent to gather clues, revisit rooms, operate mechanisms, and complete a sequence of physical actions to escape.}
\label{fig:teaser}
\end{figure}

\section{Introduction}
\label{sec:intro}

Recent advances in foundation models have enabled agents to perform complex tasks in digital environments through reasoning and tool use, including operating desktop applications~\cite{yao2023react,xie2024osworld}. These capabilities are now extending to the physical world, where general-purpose models can control robots as robot-use agents (RUAs)~\cite{robowild2026}. To study and evaluate these agents, we need diverse physical environments in which agents can explore, reason, act, and receive reliable feedback over long horizons.

Robot-use agents must connect perception and reasoning with physical actions. They need to actively gather information, interact with objects, and adapt their plans as the environment changes. Physical actions can also have irreversible consequences, so an early mistake may prevent the agent from completing the task. Evaluating these capabilities therefore requires environments that combine complex task dependencies, meaningful physical interactions, and verifiable task outcomes.

Escape rooms provide a natural setting for this purpose. Given an escape objective and shared interaction rules, an agent must explore unfamiliar rooms, search for clues, discover the relationships between objects and mechanisms, and perform a sequence of physical actions. The agent must decide not only how to act, but also what to do next. This brings exploration, reasoning, memory, planning, and physical execution together within a single task. As shown in \Cref{fig:teaser}, escaping may require gathering information across multiple rooms, combining scattered clues, and operating physical mechanisms in the correct order.

Existing benchmarks address different aspects of these challenges. Robot manipulation benchmarks provide rich physical interactions but often focus on tasks with predefined objectives and relatively short execution horizons. Embodied agent benchmarks support longer tasks but often rely on high-level action interfaces. Escape-room benchmarks such as EscapeBench~\cite{qian2024escapebench} and EscapeCraft~\cite{wang2025escapecraft} provide complex reasoning tasks but do not require motor-level robot control in a physics simulator. There remains a need for extensible physical environments that support long-horizon interaction and reliable task verification.

To address this need, we introduce \textbf{RoboEscape}, a framework for generating verifiable escape rooms for robot-use agents. RoboEscape generates levels by composing reusable mechanisms, which we call \textbf{atoms}. Each candidate level is checked by a symbolic solver, and its reference plan is then executed by a controller in Isaac Sim. Only levels that pass both stages are accepted, so every admitted level has a reference solution successfully executed in simulation. RoboEscape supports different levels of difficulty by varying room layouts, task dependencies, split clues, decoy clues, and irreversible actions. Beyond verifying escape success, the symbolic representation of each level also enables automatic progress measurement and detailed failure analysis.

We construct \numTotalLevels physically verified levels across \numTiersWord difficulty tiers and conduct 560 scored evaluation attempts involving \numModels models. Agents control a mobile manipulator through \numRobotToolsWord robot control tools and a sandboxed shell, without access to ground-truth object poses or predefined grasping routines. The best observed escape rates are 60\% on single-room levels and 18.8\% on multi-room levels. Our analysis identifies recurring manipulation failures and irreversible stranding, and examines how agents maintain memory across repeated context compactions. These findings highlight the gap between current foundation models and reliable autonomous robot use.

\newcommand{\yes}{{\color{green!55!black}\ding{51}}}
\newcommand{\no}{{\color{red!70!black}\ding{55}}}
\newcommand{\partly}{{\color{orange!85!black}$\sim$}}
\begin{table*}[!t]
\centering
\caption{\textbf{Comparison with Related Robot Benchmarks.} \emph{Extensible}: new tasks generated automatically. \emph{Search}: information must be found. \emph{Chain}: steps depend on earlier ones. \emph{Traps}: built-in irreversible mistakes. \partly: partial support.}
\label{tab:compare}
\footnotesize
\settowidth{\dimen0}{Long-Horizon}\advance\dimen0 by -4pt\edef\cw{\the\dimen0}
\begin{fittab}{\textwidth}{l|ccccccc}
\toprule
\hdrow Benchmark & \makebox[\cw]{Extensible} & \makebox[\cw]{RUA} & \makebox[\cw]{Mobile} & \makebox[\cw]{Long-Horizon} & \makebox[\cw]{Search} & \makebox[\cw]{Chain} & \makebox[\cw]{Traps} \\
\dblrule
LIBERO~\cite{liu2023libero} & \partly & \no & \no & \partly & \no & \partly & \no \\
RoboTwin 2.0~\cite{chen2025robotwin2} & \partly & \no & \no & \no & \no & \no & \no \\
RoboCasa~\cite{nasiriany2024robocasa} & \partly & \no & \yes & \partly & \no & \partly & \no \\
BEHAVIOR-1K~\cite{li2022behavior1k} & \no & \no & \yes & \yes & \no & \partly & \no \\
RoboDojo~\cite{chen2026robodojo} & \no & \no & \no & \partly & \no & \partly & \no \\
\midrule
EmbodiedBench~\cite{yang2025embodiedbench} & \no & \yes & \partly & \partly & \no & \partly & \no \\
RoboQuest~\cite{renhang2026roboquest} & \partly & \yes & \yes & \partly & \yes & \partly & \partly \\
RoboWild~\cite{robowild2026} & \no & \yes & \yes & \partly & \yes & \partly & \no \\
RoboUniverse~\cite{liu2026robouniverse} & \yes & \yes & \no & \no & \no & \no & \no \\
\midrule
RoboEscape \textbf{(Ours)} & \yes & \yes & \yes & \yes & \yes & \yes & \yes \\
\bottomrule
\end{fittab}
\end{table*}

\section{Related Work}

\label{sec:related}

\Cref{tab:compare} summarizes the capabilities covered by related robot benchmarks and the setting evaluated by RoboEscape.

\noindent\textbf{Escape Rooms and Games.}
EscapeBench~\cite{qian2024escapebench} uses escape-room games to test how language agents uncover goals and use tools in unfamiliar ways.
EscapeCraft~\cite{wang2025escapecraft} provides a 3D environment for MM-Escape, which examines how multimodal agents explore and use clues.
AgentEscapeBench~\cite{guo2026agentescapebench} structures tool-use tasks as dependency graphs over tools and items.
HATCH~\cite{charania2026hatch} specifies a physical robot escape room where sensor readings confirm each completed task and unlock the next.
TextWorld~\cite{cote2018textworld}, the NetHack Learning Environment~\cite{kuttler2020nethack}, Crafter~\cite{hafner2022crafter}, and BALROG~\cite{paglieri2025balrog} use games to study long-horizon decision-making.
Procgen~\cite{cobbe2020procgen} uses generated levels to test generalisation, and MirrorCraft~\cite{gao2026mirrorcraft} pairs episodes with different hidden rules.
AgentBench~\cite{liu2024agentbench} and OSWorld~\cite{xie2024osworld} evaluate digital tool use, and MMT-Bench~\cite{ying2024mmtbench} covers static multimodal tasks.

\noindent\textbf{Embodied Agent Benchmarks.}
ALFRED~\cite{shridhar2020alfred} and ALFWorld~\cite{shridhar2021alfworld} study household instruction following.
BEHAVIOR-1K~\cite{li2022behavior1k} and Habitat 2.0~\cite{szot2021habitat} support household activities in physics-based simulation.
EmbodiedBench~\cite{yang2025embodiedbench}, Embodied Agent Interface~\cite{li2024embodied}, and VisualAgentBench~\cite{liu2024visualagentbench} evaluate decision-making across embodied tasks.
RoboWild~\cite{robowild2026} evaluates vision-language models as robot-use agents across simulated scenes and robot embodiments.
COIN~\cite{wang2026coin} tests how agents handle dependencies between interactions, and Embodied Playground~\cite{chen2026embodied} covers physical, strategic, and spatial reasoning over long horizons.
RoboQuest~\cite{renhang2026roboquest} uses a motor-level interface to study how agents search for objects, inspect them, and test unfamiliar tools.
EmbodiedLab~\cite{gao2026embodiedlab} asks agents to infer hidden properties through physical experiments.
The Interventional Memory Evaluation Protocol~\cite{luo2026beyond} tests how changes to an agent's memory affect later decisions.
RoboEscape combines cross-room information dependencies with physical manipulation, so a clue found in one room can determine how the robot must operate a mechanism in another.

\noindent\textbf{Language Models for Robot Control.}
SayCan~\cite{ahn2022saycan} and Inner Monologue~\cite{huang2022inner} use language models to select and sequence robot skills.
Code as Policies~\cite{liang2023code} synthesises executable control programs, and VoxPoser~\cite{huang2023voxposer} composes spatial value maps for control.
ReAct~\cite{yao2023react} interleaves reasoning and action, and Voyager~\cite{wang2023voyager} builds reusable skills in Minecraft.
Vision-language-action models such as RT-2~\cite{brohan2023rt2}, OpenVLA~\cite{kim2024openvla}, and $\pi_0$~\cite{black2024pi0} map observations and language instructions to robot actions.
In RoboEscape, a general-purpose vision-language model interprets camera images, decides what to do next, and operates the robot through control tools.

\noindent\textbf{Procedural Generation and Verification.}
ProcTHOR~\cite{deitke2022procthor} generates indoor scenes at scale.
RoboCasa~\cite{nasiriany2024robocasa}, ManiSkill3~\cite{tao2024maniskill3}, LIBERO~\cite{liu2023libero}, and Orbit~\cite{mittal2023orbit} provide simulation environments for robot learning and manipulation.
RoboGen~\cite{wang2024robogen} and GenSim~\cite{wang2024gensim} use language models to generate robot tasks in simulation.
World Craft~\cite{sun2026worldcraft} builds visualizable worlds from text with agents, and Yume-1.5~\cite{mao2026yume} generates explorable video worlds that WBench~\cite{ying2026wbench} evaluates over multi-turn interaction.
RoboEscape builds levels from mechanisms specified by preconditions and effects in the style of the Planning Domain Definition Language~\cite{mcdermott1998pddl}.
A state-space search~\cite{helmert2006fast} finds a symbolic solution, and a reference controller must execute it successfully in Isaac Sim before the level is admitted.
After a failed attempt, the same symbolic representation allows us to test whether escape is still possible from the final state and measure the length of a shortest remaining plan.

\begin{figure*}[!t]
\centering
\includegraphics[width=\textwidth]{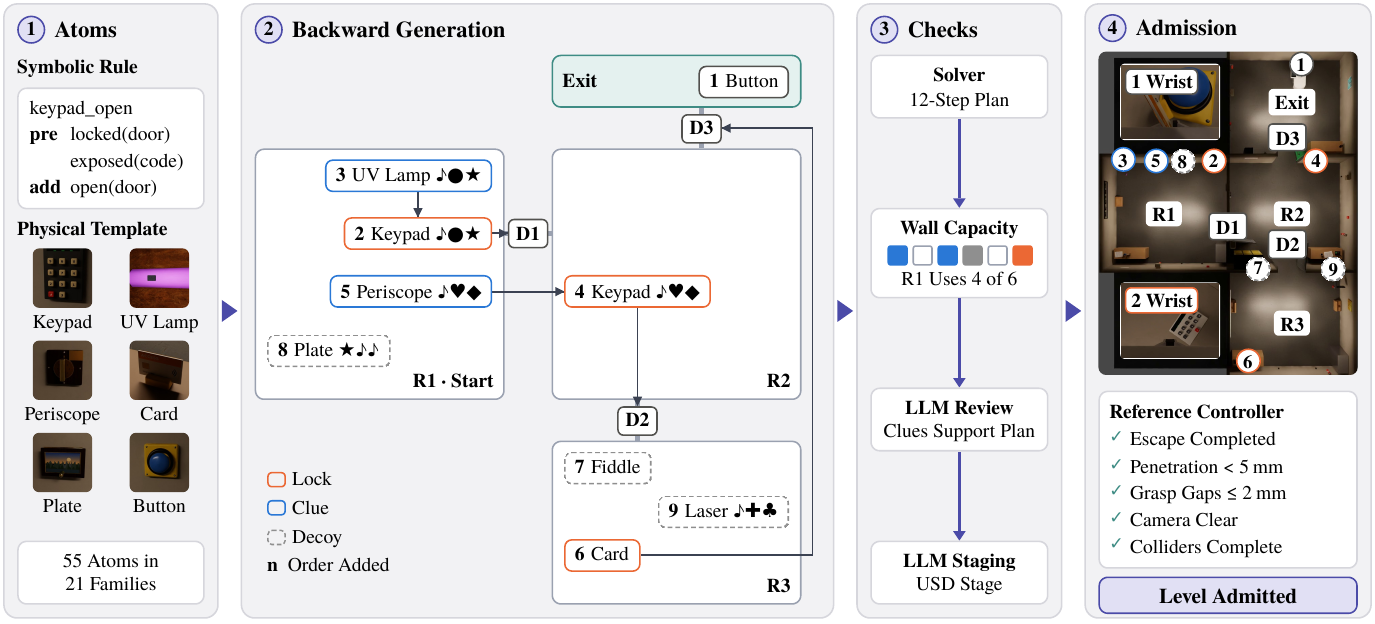}
\caption{\textbf{How a RoboEscape Level Is Built.} (1) Atoms pair symbolic rules with physical templates. (2) Backward chaining adds each door's opener and its clues in the numbered order. (3) Drafts pass planning, capacity, and LLM review. (4) A reference controller solves the level in Isaac Sim, shown overhead with atoms and doors labelled as in the map.}
\label{fig:pipeline}
\end{figure*}

\section{RoboEscape}
\label{sec:roboescape}

A RoboEscape level consists of rooms linked by doors, a mobile manipulator, and an exterior confirmation button.
The robot must move its entire base outside and press the button to escape.
Each level pairs a symbolic task specification with a physical scene in Isaac Sim 5.1.
The symbolic specification defines the task dependencies and supports state search, while the physical scene determines what the robot observes and can execute.
\Cref{fig:pipeline} shows how a symbolic draft becomes a physically verified level.

\subsection{Symbolic Representation}
\label{subsec:symbolic}

\noindent\textbf{Mechanism Atoms.}
An atom is a reusable mechanism specification in the precondition-and-effect style of the Planning Domain Definition Language~\cite{mcdermott1998pddl}.
It defines typed object roles, parameters, a Boolean precondition over state facts, and the facts added or deleted when it is triggered.
An atom that reveals information also identifies the evidence produced by the operation, such as a code exposed by moving a picture.
Room transitions and object pickup are separate actions in the planner.
The atom library defines 61 atoms. Of these, 55 have physical templates spanning 21 mechanism families, and 6 are not yet supported physically.
The generator enables all 55 implemented atoms by default and 46 in the Easy scale-test configuration.
The \numTotalLevels frozen levels contain 40 distinct atom types, with 36 across Easy to Pro and 21 in the Basic tier.

\noindent\textbf{Reference Plans.}
Breadth-first search over symbolic states returns a shortest goal-reaching action sequence for each accepted draft.
We use this sequence as the reference plan for physical validation and to set the robot call budget.
An edge in the plan's dependency graph connects an action that establishes a fact to a later action that requires it.
This graph captures dependency depth and the lengths of evidence chains.
We use separate reachability tests to identify sampled crossings after which no valid symbolic escape plan remains.

\noindent\textbf{Example Level.}
The level in \Cref{fig:teaser} has four rooms and two keypads in the starting room.
A dial and a laser panel reveal complementary fragments of the first code, which unlocks the second room.
A binder and a flip plate in that room reveal the second code.
The robot must return to the starting room to enter it and proceed through a one-way door.
Access cards unlock the fourth room and the exterior door.
Colour marks link each keypad to its clues, so the agent must assemble evidence from several devices and revisit an earlier room.

\begin{table}[!t]
\centering
\caption{\textbf{Difficulty Tiers.} Generator settings across the \numTiersWord tiers, with reference plan lengths and trap-door flags.}
\label{tab:tiers}
\small
\renewcommand{\arraystretch}{1.1}
\begin{fittab}{0.82\textwidth}{l|cccc|cc}
\toprule
\hdrow Tier & Rooms & Decoys & Split & One-Way & Plan & Levels \\
\dblrule
Basic & 1 & 0 & \no & \no & 3--5 & \numBasicLevels \\
Easy & 3 & 2 & \no & \no & 10--18 & \numLevelsPerTier \\
Medium & 4 & 3 & \yes & \yes & 13--20 & \numLevelsPerTier \\
Hard & 4 & 4 & \yes & trap & 16--18 & \numLevelsPerTier \\
Pro & 6--12 & 6 & \yes & trap & 21--30 & \numLevelsPerTier \\
\bottomrule
\end{fittab}
\end{table}

\begin{figure}[!t]
\centering
\includegraphics[width=\textwidth]{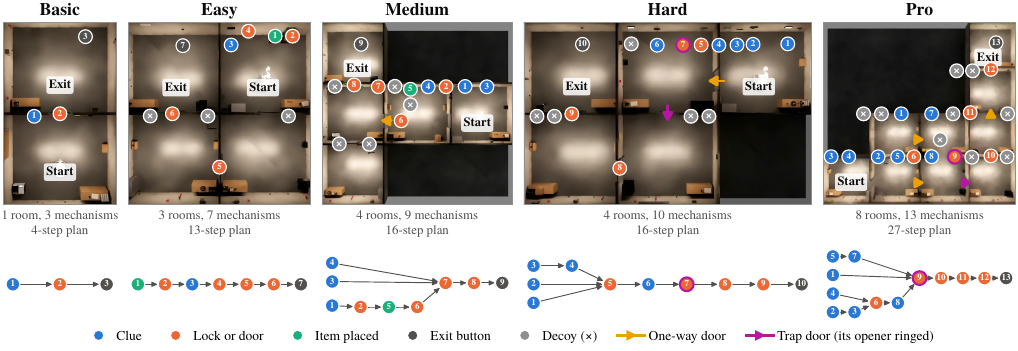}
\caption{\textbf{One Level per Difficulty Tier.} Overhead views (top) and plan dependency graphs (bottom) of one level per tier, each view at its own scale. Numbered nodes follow plan order, edges show prerequisites, and grey crosses mark decoys.}
\label{fig:tiers}
\end{figure}

\subsection{Procedural Generation}
\label{subsec:generation}

The \numTiersWord difficulty tiers of the evaluation combine these controls as listed in \Cref{tab:tiers}. \Cref{fig:tiers} shows one level of each tier.
Across the \numMainLevels multi-room evaluation levels, the reference plans have 60 distinct dependency-graph shapes and 79 distinct graphs when nodes are labelled with their atom types.
From Easy to Pro, the mean longest dependency chain grows from 6.3 to 9.4 atoms, and the mean number of atoms with two or more prerequisites rises from 0.4 to 2.4.

\noindent\textbf{Backward Construction.}
The generator grows a connected room layout on a grid and can add connections that form cycles.
Starting from the exit requirements, it selects an atom that establishes each required fact and recursively supplies that atom's preconditions.
It uses lower-cost producers once it exhausts the budget for random choices.
For a door that first connects a new room to the layout, its prerequisites are placed in earlier rooms.
This prevents placing the object that opens a door beyond that same door.
\Cref{fig:pipeline} numbers the atoms of a three-room Easy level in this order, from the exit button to the two keypads, their clues in the starting room, the access card in the third room, and finally a distractor and two decoys.
We run structural generator ablations on 400 draws per tier using the Easy, Medium, and Hard settings in \Cref{tab:tiers}.
For Pro, we use seven-room layouts, of which 308 of 400 draws contain a cycle, and the remaining 92 are excluded from the Pro denominator.
From Easy to Pro, 1\%, 14\%, 26\%, and 84\% of these draws have no symbolic solution.
Without the placement rule, 91\%, 98\%, 99.5\%, and 99.7\% have none.
When placing a fixed part, the generator divides each eligible room's sampling weight by $(1+k)^2$, where $k$ is its current number of fixed parts.
This spreads fixed parts across multiple rooms with available wall space.
Without this weighting, fewer solvable drafts within each tier's plan-length range pass the capacity check described in \Cref{subsec:verification}, and the pass rate falls from 65\% to 53\% for Easy, from 39\% to 21\% for Medium, and from 16\% to 4\% for Hard.
For Pro, 1 of 24 such drafts passes with the weighting and none of 37 without it.

\noindent\textbf{Reasoning Controls.}
The generator controls how agents gather and combine information by distributing code fragments across two or three devices.
For example, \texttt{3\,\_\,\_} and \texttt{\_\,2\,1} specify the code \texttt{321}.
Decoys use the same shapes, symbol sets, and viewing or manipulation operations as genuine clues.
In levels with decoys, a colour mark links each keypad to its clues, and a separate colour marks the decoys.
The generator can also vary the number of distractor fixtures, spare compatible items, and containers that hide objects.

Keypad lockouts and one-way doors alter which actions remain available.
A keypad jams permanently after five incorrect codes and displays \texttt{LOCKED} in red.
A one-way door opens from its designated side and latches after the robot crosses.
If the remaining task depends on items or operations on the entry side, the robot must secure them before crossing.
We test states on the reference plan and from 30 random walks over legal actions, each at most twice the plan length.
A door is classified as a trap if at least one sampled crossing leads to a state with no valid escape plan, as confirmed by exhaustive search over reachable symbolic states.
Unflagged doors are those for which no stranding witness was found under this sampling.

\subsection{Scene Construction and Verification}
\label{subsec:verification}

\noindent\textbf{Layout and Review.}
The pipeline first generates a symbolic draft and checks the room capacity against six wall anchors per room.
GPT-6.2 Astra reviews a text replay of the reference plan to check whether the visible clues support the solution and the task sequence is coherent.
A language model then assigns mechanisms to anchors and chooses the room themes and set dressing.
We instantiate the layout on an in-memory Universal Scene Description stage and allow up to five layout revisions when a build fails.
For the level in \Cref{fig:pipeline}, the reference plan has 12 actions and the starting room uses four of its six wall anchors.

\noindent\textbf{Physical Admission.}
The reference controller executes the symbolic plan in Isaac Sim.
We record robot and object contacts reported by PhysX at each physics substep.
Admission requires a completed escape, maximum contact penetration below 5\,mm, and measured visual gaps of at most 2\,mm at grasps and resting contacts.
The wrist camera must stay outside solid geometry.
Each visible surface must correspond to a collider, including the support for printed markings.

\noindent\textbf{Pipeline Yield.}
We ran the full pipeline on 100 retained solvable drafts per tier using the Easy, Medium, and Hard settings in \Cref{tab:tiers}.
For Pro, we retained 20 drafts each at 5, 6, 7, 8, and 9 rooms.
This differs from the frozen Pro evaluation set, which spans 6 to 12 rooms, and from the structural ablations in \Cref{subsec:generation}, which use seven rooms.
Obtaining 100 retained drafts per tier required 108, 132, 236, and 1{,}139 raw generator draws from Easy to Pro, with generation taking at most 10\,s per retained draft.
The capacity check removed 36, 66, 88, and 96 of the retained drafts, in most cases because the starting room could not hold its wall-mounted parts.
Review removed 16 more.
Of the 98 drafts that reached Isaac Sim, the reference controller escaped in 73, and 63 also met the admission criteria, yielding 39, 15, 7, and 2 admitted levels per 100 retained drafts (or 39/108, 15/132, 7/236, and 2/1{,}139 per raw generator draw).
Of the ten levels that passed initial execution but failed admission, seven had a grasp gap above 2\,mm, and three did not escape on the second execution.
The physical admission stage alone took 15 to 39 minutes of one simulator process per level, excluding generation, review, staging, and initial verification.
The 63 admitted levels have 32 distinct reference-plan dependency-graph shapes and 60 distinct graphs when nodes are labelled with their atom types.
\Cref{fig:generation} in \Cref{app:levels} traces each tier through these stages and plots the two generator ablations of \Cref{subsec:generation}.
\Cref{app:provenance} lists 49 passing checks on the symbolic bridge layer and 17 passing rigid-body part checks in Isaac Sim.

\noindent\textbf{Transition Checks.}
Room transitions follow declared connections and require an open door when one is present.
One-way doors permit crossings in their designated direction.
Crossing violations count as bypasses.
A pressure plate is activated by a weight resting on the plate after release from the gripper.
The same transition and pressure-plate rules apply to the reference controller and to evaluated agents.

\subsection{Physical Instantiation}
\label{subsec:physical}

\noindent\textbf{Mechanism Templates and State Updates.}
The scene builder maps each atom instance to a parameterised mechanism and places wall-mounted parts at the assigned anchors.
A bridge converts measured body poses, joint motion, part seating, and button press events into symbolic facts.
An atom applies its effects when its logical precondition and its physical trigger both hold.
For example, a correct keypad entry releases the latch and actuates the corresponding door.
For effects that depend on an ongoing physical condition, the bridge updates the facts when that condition changes, so a plate-held door relocks when the weight leaves.

\noindent\textbf{Proxy Mechanisms.}
A proxy uses a physical trigger to disclose content specified when the level is built.
The evaluated proxies use direct manipulation or a designated base placement as their trigger.
A valve-driven gauge, for example, displays a preset value after the agent turns the valve.

\noindent\textbf{Visual Feedback and Geometry.}
Door lamps show red when locked and green when unlocked.
Keypads echo input and have a reset key, and pressed buttons light up.
Rooms use physically based materials, rounded geometry, ceiling lighting, and scene dressing.
The camera model applies vignetting, chromatic aberration, blur, noise, and compression, and agents get no ground-truth masks, as in complex-scene segmentation~\cite{ding2025mosev2}.
Colliders match visible geometry, and printed markings within 2\,mm of a surface use its collider.

\noindent\textbf{Robot and Simulation.}
PandaOmron combines a Franka Panda arm, an Omron-style mobile base, and a basket for up to three items.
Finite-force planar joints let the base translate and turn, with constrained height and tilt.
The simulator integrates physics at 240\,Hz and applies control at 30\,Hz.
The gripper's minimum height with the palm down is 0.40\,m, which places objects on the floor beyond its reach.

\noindent\textbf{Mechanism Tolerance.}
We replay the reference controller on 17 calibration levels covering 40 mechanism types and perturb its grasp, press, and placement targets by 0, 1, 2, or 4\,cm.
For each nonzero magnitude, we run two trials per level, sampling one perturbation direction per object and keeping it fixed throughout the trial.
Full-level escapes occur in 17 of 17 trials at 0\,cm, 21 of 34 at 1\,cm, 3 of 34 at 2\,cm, and 0 of 34 at 4\,cm.
At 1\,cm, failures occur on rotary mechanisms such as pipe joints, indexed drums, laser mirrors, and dials.
At 2\,cm, failures also occur during object pickup, insertion, card swiping, and keypad entry.
At 4\,cm, the controller still operates some instances of powered doors, sliders, winches, levers, and magnets.
These trials measure sensitivity to target localisation errors during reference-plan execution.

\section{Evaluation Protocol}
\label{sec:protocol}

\noindent\textbf{Motor Interface.}
The agent observes and controls the robot through \numRobotToolsWord tools.
\texttt{observe} returns a composite image with three $480\times360$ colour views from the left, right, and wrist cameras at the current simulation time.
It also returns joint angles and velocities, finger opening, the gripper pose relative to the base, and the planar base pose relative to its start.
The basket reports anonymous identifiers for the objects it contains.
The agent infers object poses and mechanism states by inspecting the camera views.

\texttt{base} applies forward, lateral, and angular velocities for a requested duration.
\texttt{arm} specifies a relative translation and rotation of the gripper in the base frame, and \texttt{gripper} sets the finger opening.
\texttt{wait} advances the simulation while holding position, and \texttt{finish} ends the attempt.
The agent composes grasping and manipulation from these commands.
The simulator interrupts arm or base motion when monitored contact penetration exceeds 2\,mm and reports the motion completed before the interruption.
A sandboxed shell with a separate call counter supports notes and image analysis in Python.

\noindent\textbf{Task Information.}
The prompt states the escape objective, reachable workspace, and consequence of dropping an object onto the floor.
It defines the shared conventions for door lamps, one-way signs, colour-matched tools and clues, pressure plates, close-door buttons, airlocks, split codes, and the keypad lockout.
The agent discovers the particular layout, clues, and mechanism dependencies through interaction.

\noindent\textbf{Robot Call Budget.}
All models receive the same robot call budget for a given level.
We set it from the symbolic reference plan as
\begin{equation}
B = 60 + 20\,m + 100\,a,
\end{equation}
where $m$ counts room transitions and $a$ counts mechanism operations and object pickups.
A plan with two room transitions and seven other actions receives 800 calls.
We calibrated this allowance on 25 successful GPT-6.2 Sol pilot attempts across the calibration ladder.
These attempts used up to 64.7 robot calls per reference step, or 66.6 per mechanism operation or object pickup after subtracting the fixed and room-transition allowances.
We therefore allocate 100 calls per mechanism operation or object pickup.

\noindent\textbf{Model and Harness Settings.}
\Cref{tab:main} identifies the \numModelsWord vision-language models from \numFamiliesWord model families and the harness used for each, with complete serving and accounting details in \Cref{app:provenance}.
GPT-6.2 Sol, GPT-6.2 Astra, DeepSeek-V4.1-Flash, and LongCat-2.5 play all \numTotalLevels levels across all \numTiersWord tiers, and Claude Opus 5.5 plays the \numLevelsPerTier Basic and \numLevelsPerTier Easy levels.
Provider quotas limit evaluation coverage for the remaining models to the \numLevelsPerTier single-room Basic levels, which every model plays.
Each Basic level is built around one mechanism family, with a reference plan of 3 to 5 actions, digit-only codes, and no decoy clues, distractors, or split codes.
Its robot call budget ranges from 280 to 480.
Basic levels pass the same capacity, review, reference-controller, and admission checks as the \numMainLevels multi-room levels.
The standard reasoning setting is medium.
DeepSeek-V4.1-Flash uses the server-default high reasoning effort, except for its earliest 15 multi-room attempts, which use medium.
Qwen3.8-27B is self-hosted with vLLM in bfloat16, while all other models are accessed via API.
Codex, Antigravity, and Claude Code provide the same task prompt, robot tools, and sandboxed shell.
Each harness manages its own conversation context, and Claude Code uses a 200K-token auto-compaction window.
The resulting scores describe each model under its specific combination of harness and reasoning effort.

When an API request fails, the harness waits 120\,s and resumes the same conversation.
The physical state is held between calls.
We allow up to 30 resumptions per episode and start a fresh attempt for any episode that exhausts this allowance.

\noindent\textbf{Escape Success.}
The simulator records success when the whole base reaches the exterior, the confirmation button has been pressed, and all room transitions are valid.
The maximum base tilt over the attempt must also stay at or below $20^{\circ}$.
Escape rate is the share of scored attempts that succeed, reported separately by tier and across the multi-room levels.

\noindent\textbf{Progress Score.}
Let $d_0$ be the length of the reference plan and $d_T$ the shortest plan length from the final symbolic state, measured in symbolic actions.
For a failed attempt with a valid remaining plan, we compute progress as
\begin{equation}
P = \max\{0, 1 - d_T/d_0\}.
\end{equation}
A successful escape scores 1, and an attempt with no valid escape plan in the terminal reachability test scores 0.
We treat unlocked doors as reopenable and relax code-exposure requirements for that test.
The distance search normally requires the corresponding clues to be exposed before code entry.
When only the relaxed search finds a plan, we supply all exposure facts when calculating distance to account for displays whose contents are no longer visible.

\noindent\textbf{Interaction and Generation Cost.}
We report the median number of robot calls and the median number of separately logged shell calls per attempt.
We also report the mean number of generated tokens per attempt using the output-token count reported by the harness, including reasoning tokens when the provider reports them as output.
To compare monetary cost, we price each attempt's uncached input, cached input, and output tokens at November 2026 list prices.
For DeepSeek-V4.1-Flash, we use peak prices and also report off-peak costs. For LongCat-2.5, we use aggregator-quoted prices.

\noindent\textbf{Difficulty Tiers.}
The evaluation set contains \numTotalLevels levels with \numLevelsPerTier each in Basic, Easy, Medium, Hard, and Pro.
\Cref{tab:tiers} lists the generation settings, and \Cref{fig:levels} reports the resulting level statistics.
The reference plans for Easy, Medium, and Hard operate 6.8, 8.9, and 10.3 mechanisms on average.
From Easy to Hard, the mean number of split clues rises from 0 to 3.1 and that of one-way doors from 0 to 2.0.
Pro levels contain 6 to 12 rooms with a cycle in the room graph.
These levels average 13.2 mechanisms in the reference plan, 4.8 split clues, 6.0 decoys, and 4.3 one-way doors per level.

\begin{table}[!t]
\centering
\caption{\textbf{Main Results.} Escape rates with mean progress in parentheses, both in percent, across Basic (\numBasicLevels levels) and E--P (\numMainLevels multi-room levels, with Opus evaluated on Basic and Easy). Right columns report median calls and mean output tokens on E--P for the top four rows and on Basic for the remaining rows.}
\label{tab:main}
\footnotesize
\renewcommand{\arraystretch}{1.1}
\begin{fittab}{\textwidth}{l|l|cccccc|ccc}
\toprule
\hdrow  &  &  &  &  &  &  &  & Robot & Shell & Output \\
\hdrow \multirow{-2}{*}{Model} & \multirow{-2}{*}{Harness} & \multirow{-2}{*}{Basic} & \multirow{-2}{*}{Easy} & \multirow{-2}{*}{Medium} & \multirow{-2}{*}{Hard} & \multirow{-2}{*}{Pro} & \multirow{-2}{*}{E--P} & calls & calls & tokens \\
\dblrule
\raisebox{-0.2em}{\includegraphics[height=1.0em]{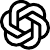}}\hspace{2.5pt}GPT-6.2 Sol & \raisebox{-0.2em}{\includegraphics[height=1.0em]{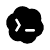}}~Codex & 60 (64) & 35 (57) & 30 (49) & 5 (20) & 5 (26) & 19 (38) & \num{1.8em}{1086} & \num{1.4em}{184} & \num{2.2em}{158K} \\
\raisebox{-0.2em}{\includegraphics[height=1.0em]{figures/icons/openai.pdf}}\hspace{2.5pt}GPT-6.2 Astra & \raisebox{-0.2em}{\includegraphics[height=1.0em]{figures/icons/codex.pdf}}~Codex & 60 (67) & 45 (56) & 20 (31) & 0 (4) & 0 (16) & 16 (27) & \num{1.8em}{288} & \num{1.4em}{22} & \num{2.2em}{41K} \\
\raisebox{-0.2em}{\includegraphics[height=1.0em]{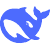}}\hspace{2.5pt}DeepSeek-V4.1-Flash & \raisebox{-0.2em}{\includegraphics[height=1.0em]{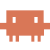}}~Claude Code & 0 (4) & 0 (4) & 0 (3) & 0 (6) & 0 (4) & 0 (4) & \num{1.8em}{1100} & \num{1.4em}{758} & \num{2.2em}{2225K} \\
\raisebox{-0.2em}{\includegraphics[height=1.0em]{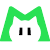}}\hspace{2.5pt}LongCat-2.5 & \raisebox{-0.2em}{\includegraphics[height=1.0em]{figures/icons/claudecode.pdf}}~Claude Code & 0 (2) & 0 (1) & 0 (1) & 0 (3) & 0 (1) & 0 (1) & \num{1.8em}{123} & \num{1.4em}{39} & \num{2.2em}{76K} \\
\midrule
\raisebox{-0.2em}{\includegraphics[height=1.0em]{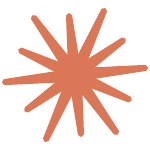}}\hspace{2.5pt}Claude Opus 5.5 & \raisebox{-0.2em}{\includegraphics[height=1.0em]{figures/icons/claudecode.pdf}}~Claude Code & 15 (34) & 0 (22) & -- & -- & -- & -- & \num{1.8em}{341} & \num{1.4em}{39} & \num{2.2em}{117K} \\
\raisebox{-0.2em}{\includegraphics[height=1.0em]{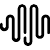}}\hspace{2.5pt}MiniMax-M3.1-Flash & \raisebox{-0.2em}{\includegraphics[height=1.0em]{figures/icons/claudecode.pdf}}~Claude Code & 0 (5) & -- & -- & -- & -- & -- & \num{1.8em}{376} & \num{1.4em}{728} & \num{2.2em}{1040K} \\
\raisebox{-0.2em}{\includegraphics[height=1.0em]{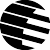}}\hspace{2.5pt}Kimi-K3.1-Pro & \raisebox{-0.2em}{\includegraphics[height=1.0em]{figures/icons/claudecode.pdf}}~Claude Code & 5 (12) & -- & -- & -- & -- & -- & \num{1.8em}{379} & \num{1.4em}{13} & \num{2.2em}{46K} \\
\raisebox{-0.2em}{\includegraphics[height=1.0em]{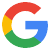}}\hspace{2.5pt}Gemini 4 Hydrogen & \raisebox{-0.2em}{\includegraphics[height=1.0em]{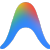}}~Antigravity & 25 (39) & -- & -- & -- & -- & -- & \num{1.8em}{142} & \num{1.4em}{1} & \num{2.2em}{63K} \\
\raisebox{-0.2em}{\includegraphics[height=1.0em]{figures/icons/google.pdf}}\hspace{2.5pt}Gemini 4 Neon & \raisebox{-0.2em}{\includegraphics[height=1.0em]{figures/icons/claudecode.pdf}}~Claude Code & 60 (66) & -- & -- & -- & -- & -- & \num{1.8em}{241} & \num{1.4em}{44} & \num{2.2em}{163K} \\
\raisebox{-0.2em}{\includegraphics[height=1.0em]{figures/icons/google.pdf}}\hspace{2.5pt}Gemini 4 Argon & \raisebox{-0.2em}{\includegraphics[height=1.0em]{figures/icons/claudecode.pdf}}~Claude Code & 30 (41) & -- & -- & -- & -- & -- & \num{1.8em}{114} & \num{1.4em}{71} & \num{2.2em}{356K} \\
\raisebox{-0.2em}{\includegraphics[height=1.0em]{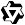}}\hspace{2.5pt}Qwen3.8-27B & \raisebox{-0.2em}{\includegraphics[height=1.0em]{figures/icons/claudecode.pdf}}~Claude Code & 0 (2) & -- & -- & -- & -- & -- & \num{1.8em}{374} & \num{1.4em}{215} & \num{2.2em}{806K} \\
\bottomrule
\end{fittab}
\end{table}

\section{Experiments}
\label{sec:experiments}

The evaluation in \Cref{sec:protocol} assigns one scored attempt per model and level.
For each model, \Cref{tab:main} reports escape rates and mean progress for tiers with complete evaluation coverage.

\subsection{Escape Success and Interaction Cost}
\label{subsec:main}

\noindent\textbf{Escape Rates.}
GPT-6.2 Sol in Codex escaped 15 of the \numMainLevels multi-room levels (18.8\%, 95\% Wilson interval 11.7--28.7\%), comprising 7 Easy, 6 Medium, 1 Hard, and 1 Pro.
GPT-6.2 Astra in Codex escaped 13 (16.2\%, 95\% Wilson interval 9.7--25.8\%), comprising 9 Easy, 4 Medium, and none of the 40 Hard and Pro levels.
On the same levels, both models escaped 7, only GPT-6.2 Sol escaped 8, and only GPT-6.2 Astra escaped 6. A two-sided exact McNemar test finds no statistically significant difference in their multi-room escape rates ($p=0.791$) under this single-attempt evaluation.
GPT-6.2 Astra's mean progress of 27\% is below the 38\% of GPT-6.2 Sol.
DeepSeek-V4.1-Flash and LongCat-2.5 in Claude Code escaped none of the \numMainLevels levels (95\% Wilson upper bound 4.6\%), with mean progress of 4\% and 1\%.
Claude Opus 5.5 in Claude Code escaped none of the \numLevelsPerTier Easy levels, with mean progress of 22\% against 57\% and 56\% for GPT-6.2 Sol and GPT-6.2 Astra on the same levels. It ended all \numLevelsPerTier attempts with a \texttt{finish} call, after a median of 858 robot calls.
On the \numBasicLevels single-room Basic levels, GPT-6.2 Sol and GPT-6.2 Astra each escaped 12, with mean progress of 64\% and 67\%.
Gemini 4 Hydrogen in Antigravity escapes 5, with mean progress of 39\%.
DeepSeek-V4.1-Flash and LongCat-2.5 escape none of them, with mean progress of 4\% and 2\%.
Kimi-K3.1-Pro escapes 1, with mean progress of 12\%.
Gemini 4 Argon in Claude Code escapes 6, with mean progress of 41\%.
Gemini 4 Neon in Claude Code escapes 12, as many as either GPT-6.2 model, with mean progress of 66\%.
Claude Opus 5.5 escapes 3, with mean progress of 34\%.
MiniMax-M3.1-Flash escapes none, with mean progress of 5\%.
Qwen3.8-27B escapes none, with mean progress of 2\%.

\begin{figure}[!t]
\centering
\includegraphics[width=\textwidth]{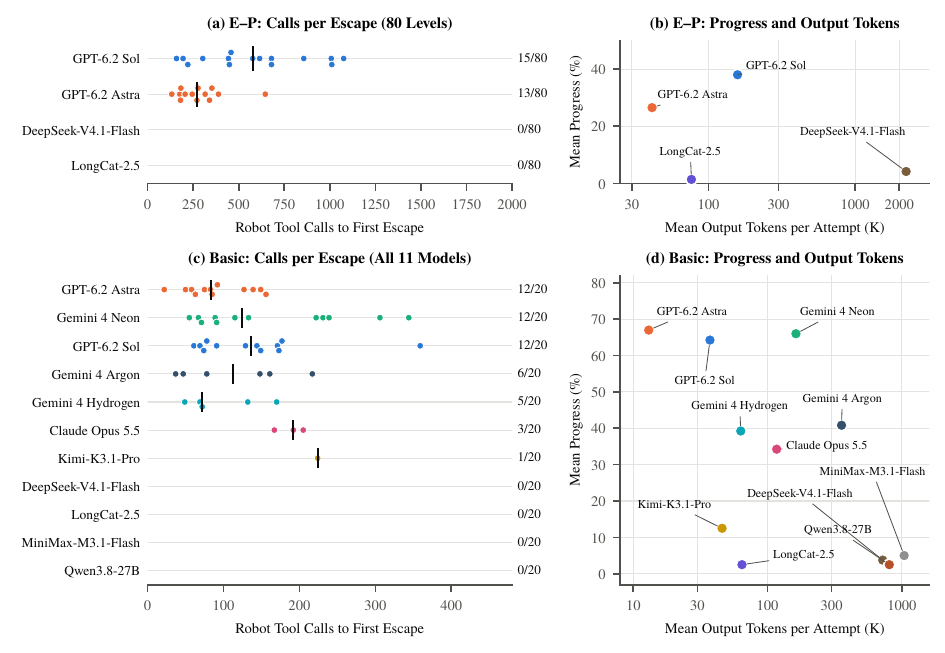}
\caption{\textbf{Robot Calls and Output Tokens.} Each dot in (a) and (c) is one escaped level at the robot calls to its first goal reach, with a bar at each model's median and escape counts at right. Panels (b) and (d) relate mean progress to mean output tokens, on the \numMainLevels E--P levels in the top row and the \numBasicLevels Basic levels in the bottom row.}
\label{fig:budget}
\end{figure}

\noindent\textbf{Robot Calls and Output Tokens.}
\Cref{fig:budget}(a) and (c) place each escape at its robot calls to first goal reach on E--P and Basic, and panels (b) and (d) relate mean progress to mean output tokens.
On Basic, GPT-6.2 Astra reaches 60\% escape within 156 robot calls, against 359 for Sol and 344 for Gemini 4 Neon, with mean output tokens per attempt of 13K, 37K, and 163K.
Among successful multi-room attempts, Astra reaches the goal in a median of 271 robot calls and Sol in 577. Their complete sessions use medians of 272 and 583 robot calls, 18 and 84 shell calls, and 18K and 66K output tokens, respectively.
On failures, Sol uses a median of 1{,}201 robot calls and 599 minutes, achieving 24\% mean progress, while Astra uses 311 calls and 147 minutes for 12\% progress.
DeepSeek-V4.1-Flash generates a mean of 2.2M output tokens per attempt for 4\% progress.

On 20 fixed multi-room levels, five per tier, mean costs at November 2026 list prices are \$28 for Sol, \$46 for Astra, \$3.7 peak (\$1.8 off-peak) for DeepSeek, and \$4.4 for LongCat.
Cache reads account for 83\% and 98\% of Sol's and DeepSeek's input tokens, so input volume alone overstates their cost difference.

\noindent\textbf{Attempt Length.}
Because attempts stop at success, model termination, or budget exhaustion, and budgets vary by level, we compare the fraction of each level's budget used within tiers.
Sol escapes after a median 25\% of the budget on Easy and 59\% on Medium, and 44 of its 65 failures use at least 90\%.
Only 5 of Astra's 67 failures reach 90\%, compared with 43 of DeepSeek's 80 attempts and 2 of LongCat's.
Within-tier rank correlations between robot calls and progress among failures range from $-0.49$ to $0.48$, so longer attempts do not consistently achieve more progress.

\noindent\textbf{Level Features.}
As detailed in \Cref{app:factors}, measured level features correlate negatively with progress across tiers, but increase together. Within tiers, no feature has a consistent association with progress across models.

\begin{figure}[!t]
\centering
\includegraphics[width=0.56\textwidth]{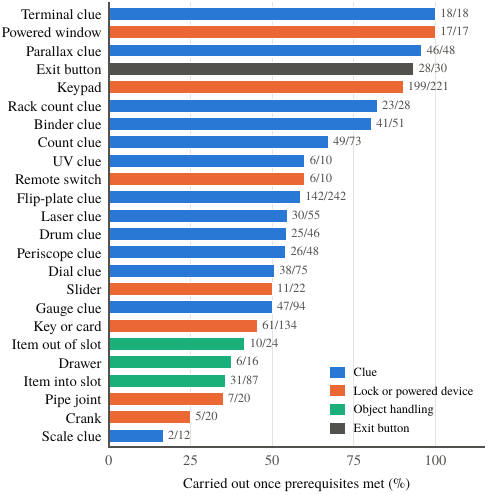}
\caption{\textbf{Where Attempts Stop.} Share of prerequisite-satisfied plan instances carried out across the \numFullModelsWord full-set models (320 attempts), for types with at least 10 instances.}
\label{fig:atoms}
\end{figure}

\subsection{Basic Tier and Failure Points}
\label{subsec:common}

\noindent\textbf{Where Attempts Stop.}
\Cref{fig:atoms} reports completion rates for plan instances whose symbolic prerequisites are satisfied, pooled across the \numFullModelsWord models evaluated on all \numMainLevels multi-room levels (320 attempts). Availability does not imply that the agent has visually inspected the mechanism.
Keypads and parallax clues are completed in 199/221 and 46/48 eligible instances, respectively. Object manipulation and rotation are harder, with completion rates of 31/87 for slot placement, 6/16 for drawers, 61/134 for keys or cards, 38/75 for dial clues, 5/20 for cranks, and 2/12 for scale clues.
Stronger models contribute most instances from later stages of the plan, and GPT-6.2 Sol and GPT-6.2 Astra account for 205 of the 221 eligible keypad instances.

\noindent\textbf{Basic Tier.}
The Basic levels isolate one mechanism family in one room, and \Cref{app:basic} reports per-level results.
Mechanism completion is the fraction of reference-plan mechanisms carried out, recorded through explicit triggers or physical state changes for drawers, slotted items, and the exit button. A mechanism is completed if its effects hold at termination or a later completed mechanism required them. Evidence coverage applies the same measure to clue mechanisms.
An attempt is symbolically stranded if no escape plan remains. We also test stranding with floor objects removed, since the gripper cannot reach them.

GPT-6.2 Sol and GPT-6.2 Astra each escape 12/20 Basic levels, compared with 15/80 and 13/80 multi-room levels.
Their median robot calls fall from 1{,}086 and 288 on E--P to 140 and 78 on Basic.
They complete 63\% and 65\% of plan mechanisms and expose 71\% and 86\% of clues on the seven Basic levels containing clue mechanisms.
Neither model is symbolically stranded in its eight failures, but three failures per model become stranded when floor objects are treated as lost. The remaining failures end through model termination or budget exhaustion while an escape plan remains.

\begin{figure}[!t]
\centering
\includegraphics[width=\textwidth]{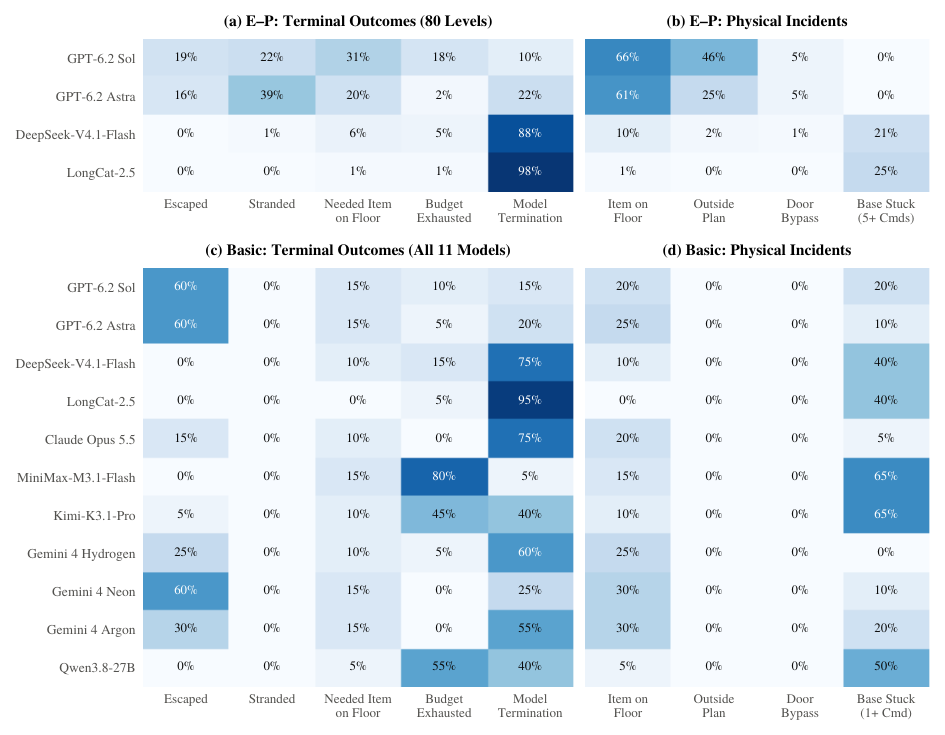}
\caption{\textbf{Terminal Outcomes and Physical Incidents.} Mutually exclusive terminal outcomes and physical incident rates on E--P (a--b, \numFullModelsWord full-set models, \numMainLevels levels, stuck base $\ge 5$ commands) and Basic (c--d, all \numModels models, \numBasicLevels levels, $\ge 1$ command).}
\label{fig:behaviour}
\end{figure}

\subsection{Terminal Outcomes and Physical Incidents}
\label{subsec:behaviour}

\noindent\textbf{Terminal Outcomes.}
\Cref{fig:behaviour}(a) and (c) classify outcomes in priority order as escape, symbolic stranding, a shortest remaining plan requiring a floor object, and then budget exhaustion or model termination. Termination includes \texttt{finish} and a final reply without another tool call.
Astra is symbolically stranded in 31/67 failures and Sol in 18/65. Treating floor objects as lost raises these counts to 47 and 43.
Among remaining failures, Sol exhausts its budget in 14 and Astra in 2. Before excluding stranded and floor-object failures, these counts are 34 and 2.
DeepSeek and LongCat end 70/80 and 78/80 attempts by model termination and are symbolically stranded in one and zero, respectively.
Scoring floor-stranded failures as zero progress lowers mean E--P progress from 38\% to 25\% for Sol and from 27\% to 23\% for Astra.

\noindent\textbf{Claude Opus 5.5 Failures.}
Claude Opus 5.5 escapes 3 Basic levels and no Easy level, against 12 and 7 for GPT-6.2 Sol and 12 and 9 for GPT-6.2 Astra.
Its \texttt{finish} calls rarely end an attempt early. Its median failure ends after 91\% of the level's robot budget on Basic and 88\% on Easy.
The gap lies mainly in finding clues. Opus reaches an evidence coverage of 14\% on the seven Basic levels containing clue mechanisms and 42\% on the 16 such Easy levels, against 71\% and 88\% for Sol and 86\% and 88\% for Astra.
Floor drops do not separate it from the GPT models, since Opus leaves objects on the floor in 13 of its 20 Easy attempts against 15 for Sol and 17 for Astra.
In its final reply Opus attributes 12 of its 37 Basic and Easy failures to a code or tool it never found, 11 to a needed object on the floor, 10 to a mechanism it located but could not grip, press, turn, or pull, and 4 to an exit button that did not register after the robot passed the exit door.

\noindent\textbf{Physical Incidents.}
\Cref{fig:behaviour}(b) and (d) count overlapping incidents, which comprise floor drops, operations outside the reference plan, invalid door crossings, and stuck-base commands.
A command is near-stationary if summed absolute planar displacement is below 5\,mm and absolute yaw change below 0.01 radians. The stuck-base threshold is five consecutive commands on E--P and one on Basic, and no Basic attempt reaches five.
Sol and Astra leave objects on the floor in 53/80 and 49/80 attempts, against 8/80 and 1/80 for DeepSeek and LongCat. The latter models encounter a stuck base in 17 and 20 attempts, compared with zero for the GPT models.
Sol and Astra operate mechanisms outside the plan in 37 and 20 attempts, which may reflect exploration. Each bypasses a door in at most four attempts.

\begin{figure}[!t]
\centering
\includegraphics[width=0.95\textwidth]{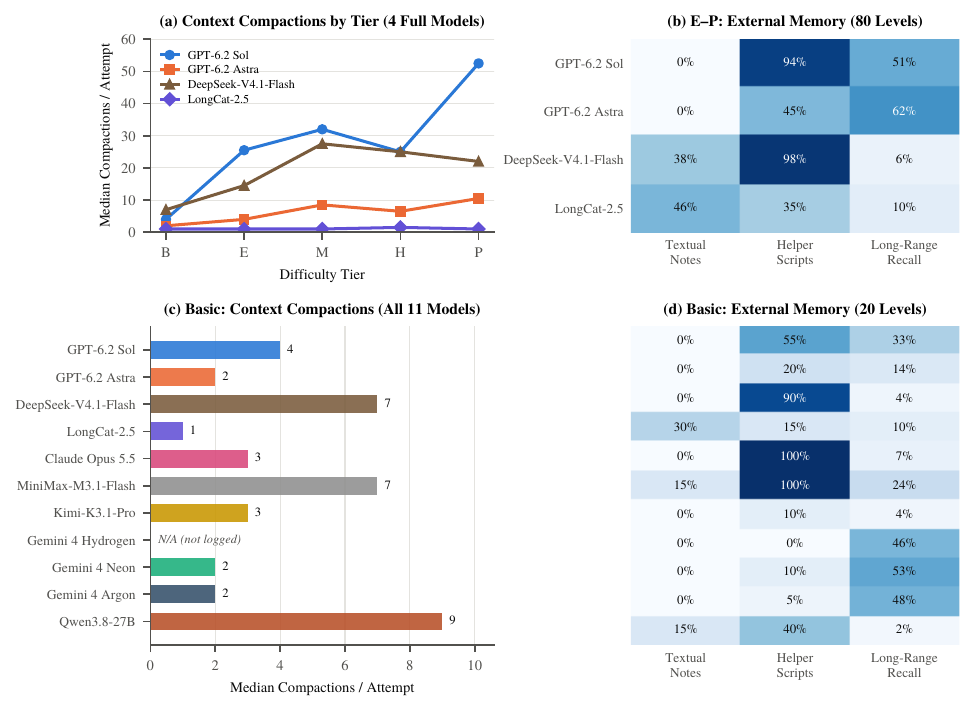}
\caption{\textbf{Memory Management and Context Compaction.} Median context compactions across tiers (a) and on Basic (c), alongside workspace usage on E--P (b) and Basic (d). Notes and scripts are measured as shares of attempts, whereas long-range recall ($\ge 15$ steps back) is measured as a share of observation queries.}
\label{fig:memory}
\end{figure}

\subsection{Memory Management and Context Compaction}
\label{subsec:memory}

\noindent\textbf{Context Compaction Pressure.}
\Cref{fig:memory}(a) and (c) show repeated context compaction during long attempts. All 80 E--P attempts of Sol, Astra, and DeepSeek trigger compaction, as do 64/80 for LongCat and all 20 Easy attempts of Opus.
E--P medians are 30.5 compactions for Sol, 7.0 for Astra, and 20.5 for DeepSeek. Successful escapes still include medians of 16 and 6 for Sol and Astra. Sol reaches a median of 52.5 compactions on Pro and a maximum of 135 across E--P.
On Basic, each model with compaction logs triggers compaction in 75--100\% of attempts, with medians ranging from 1 to 9. Antigravity does not expose counts for Gemini 4 Hydrogen.
Counts reflect both model output and harness-specific context policies.

\noindent\textbf{External Workspace Memory and Cross-Compaction Recall.}
As shown in \Cref{fig:memory}(b) and (d), LongCat and DeepSeek write textual notes in 37/80 and 30/80 E--P attempts, and Opus in 7/20 Easy attempts. Sol and Astra create none across all \numTotalLevels levels.
Instead, Sol and Astra save Python helpers in 75/80 and 36/80 E--P attempts, with 18.3 and 7.1 detected runs per saved file, compared with 4.1 for DeepSeek and 0.7 for LongCat. Sol saves 364 scripts and Astra 86, whereas DeepSeek writes 6{,}364 across 78 attempts.
Long-range retrieval accounts for 51\% of Sol's observation queries (1{,}411/2{,}769) and 62\% of Astra's (843/1{,}353), compared with 6\% for DeepSeek, 10\% for LongCat, and 7\% for Opus on Easy. Long-range means at least 15 robot steps earlier, and the percentages count queries, not attempts.
In Codex, 68\% of Sol's (1{,}824/2{,}688) and 72\% of Astra's (932/1{,}288) post-compaction queries retrieve observations captured before the latest compaction. Shell invocation rates increase 1.49$\times$ and 1.70$\times$ in the first three robot steps after compaction, consistent with recovering earlier context from the persistent workspace.
\Cref{app:memory_case} provides a Pro escape trace and examples of textual notes.

\begin{figure}[!t]
\centering
\includegraphics[width=\textwidth]{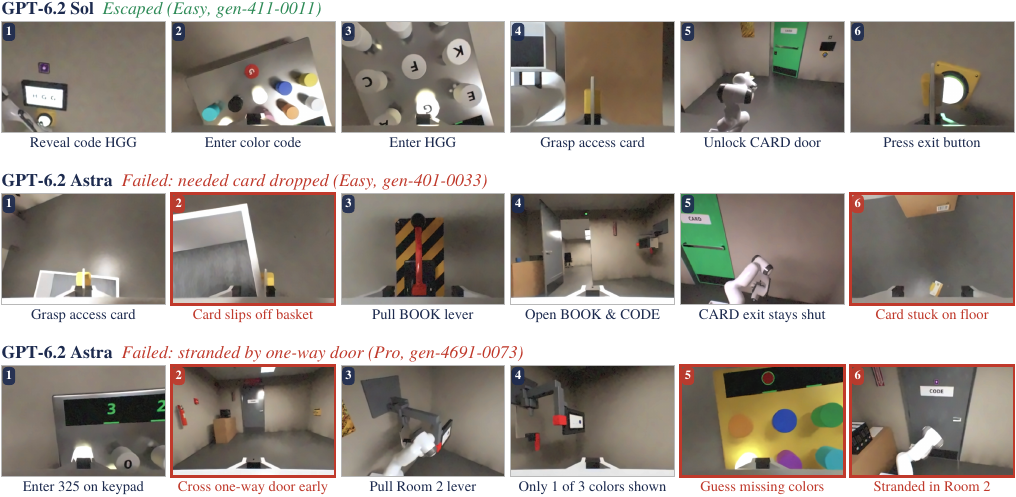}
\caption{\textbf{Formal Evaluation Episodes.} Selected camera observations in chronological order from three formal multi-room attempts, illustrating escape, dropped-item failure, and one-way door stranding. Red frames mark critical failures.}
\label{fig:cases}
\end{figure}

\subsection{Qualitative Episodes}
\label{subsec:cases}

\Cref{fig:cases} shows formal evaluation attempts illustrating the escape, dropped-item failure, and symbolic stranding outcomes of \Cref{fig:behaviour}(a).
In the successful Easy attempt (\texttt{gen-411-0011}), GPT-6.2 Sol reveals the letter clue \texttt{HGG}, enters the three-color sequence on the first keypad and \texttt{HGG} on the second, grasps the yellow access card, scans it to unlock the green \texttt{CARD} exit door, and presses the outside confirmation button.

In the second Easy attempt (\texttt{gen-401-0033}), GPT-6.2 Astra picks up the access card early, but the card slips off the rim of its basket onto the floor.
The robot still pulls the lever for the \texttt{BOOK} door and unlocks the \texttt{CODE} door, yet reaches the locked \texttt{CARD} exit without the card and returns to find it lying out of reach on the floor.
In the Pro attempt (\texttt{gen-4691-0073}), GPT-6.2 Astra enters \texttt{325} and crosses a one-way door into Room~2 before reading the purple-marked clues in Room~1.
Once the one-way door relocks behind it, pulling the Room~2 lever reveals only one of the three code colors, leaving the robot stranded behind the locked \texttt{CODE} door.

\section{Conclusion}
\label{sec:conclusion}

RoboEscape generates physically verified escape rooms that combine active information gathering, navigation, and physical manipulation over long horizons.
Each admitted level pairs a symbolic task specification with an Isaac Sim scene verified by a reference controller, enabling automatic progress measurement, reachability-based stranding checks, and mechanism-level failure analysis.
Our evaluation comprises 560 scored attempts involving \numModels models, with \numFullModelsWord evaluated on all \numTotalLevels levels across \numTiersWord difficulty tiers.
The best observed escape rate is 60\% on single-room Basic levels (12/20) and 18.8\% on the \numMainLevels multi-room levels (15/80), while Hard and Pro escape rates remain near zero.
Failures involve grasping, insertion, rotation, dropped items, premature one-way crossings, and early termination.
Successful long attempts illustrate script reuse and observation retrieval across repeated context compactions.

\noindent\textbf{Limitations.}
The evaluation covers one single-arm mobile robot in simulation.
Proxy mechanisms reveal preset values after physical triggers, and each room has six wall anchors.
Reference-controller success establishes solvability in simulation without testing human teleoperation.
Results use one scored attempt per model and level with model-specific harnesses, so they reflect model-and-harness performance without estimating variability across repeated attempts.

\clearpage
\beginappendix
\suppressfloats[t]
\begin{figure}[t]
\centering
\includegraphics[width=\textwidth]{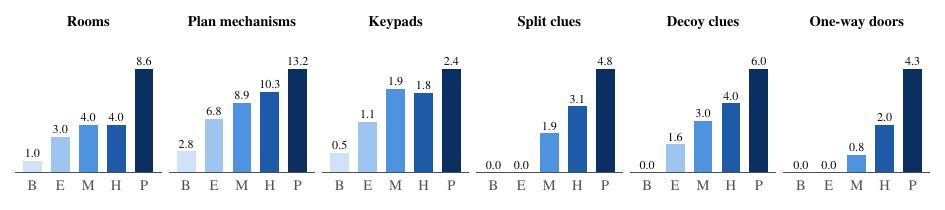}
\caption{\textbf{Level Statistics.} Mean count per level of each feature across Basic (B), Easy (E), Medium (M), Hard (H), and Pro (P). Room counts exclude the exit, plan mechanisms are operated by the reference plan, and decoy clues are unused.}
\label{fig:levels}
\end{figure}

\begin{figure}[t]
\centering
\includegraphics[width=\textwidth]{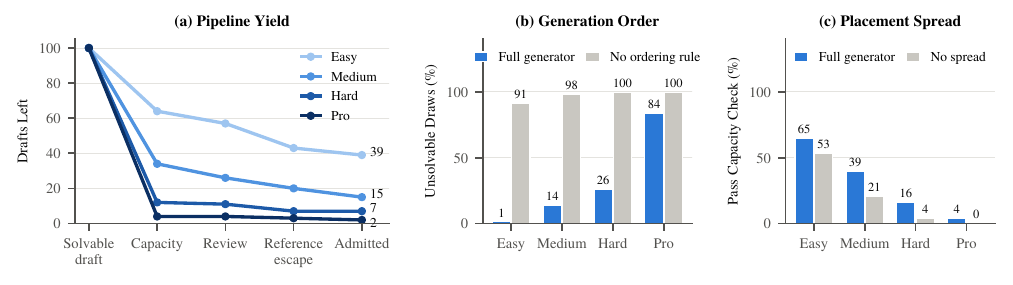}
\caption{\textbf{Generation Pipeline.} (a) Drafts retained from 100 solvable drafts per multi-room tier after capacity checks, review, reference-controller execution, and admission (Pro uses 20 each at 5--9 rooms). (b) Unsolvable share with and without prerequisite ordering. (c) Capacity-pass rate with and without placement weighting (Pro at 7 rooms, 308 cyclic of 400).}
\label{fig:generation}
\end{figure}

\section{Level Statistics and Generation Checks}
\label{app:levels}

\Cref{fig:levels} reports the mean count of each generator-controlled feature per level in each evaluation tier.
\Cref{fig:generation} tracks 100 solvable drafts per multi-room tier through the generation pipeline and shows how prerequisite ordering and the distribution of fixed parts across rooms affect symbolic solvability and capacity checks.

In addition, the symbolic bridge layer passed 49 controlled checks covering distance bounds, joint angles, seating tolerances, carried-item exclusions, door relocking, lockout after five wrong codes, and bypass detection. A further 17 standalone rigid-body part checks passed in Isaac Sim.

\begin{figure}[t]
\centering
\includegraphics[width=\textwidth]{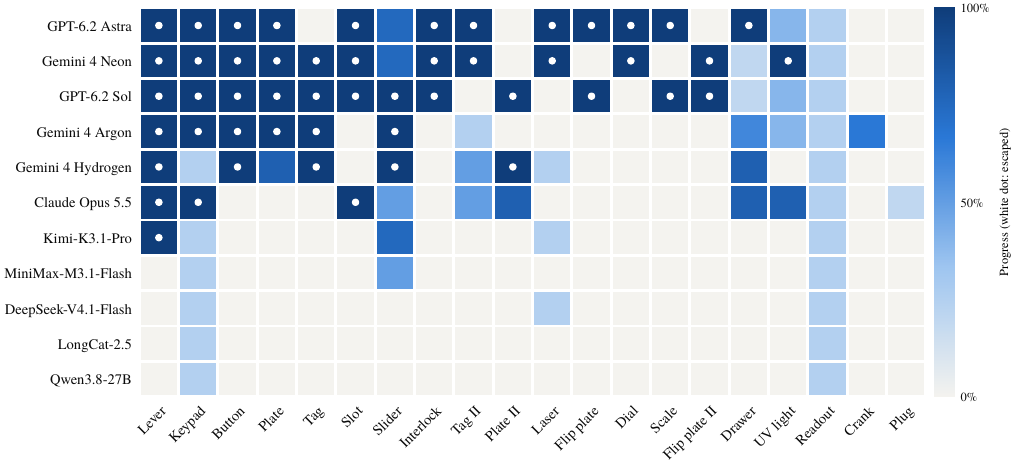}
\caption{\textbf{Basic Levels by Model.} Each cell gives a model's progress on one Basic level, and a white dot marks an escape. Columns are named by the mechanism family the level tests, with II for the family's second level, and are ordered by the number of models that escape them. Models are ordered by total progress.}
\label{fig:basic}
\end{figure}

\section{Basic Levels by Model}
\label{app:basic}

\Cref{fig:basic} shows the progress of each of the \numModelsWord models on each Basic level.
The lever level is the easiest, escaped by 7 of the \numModels models, followed by the keypad and button levels with 5 each.
No model escapes the readout, crank, or plug level.
Each of these three families is represented by a single Basic level, so zero escapes reflect those specific levels rather than all possible variants of each family.
On the readout level every model stops at 25\% progress, and on the crank level only Gemini 4 Argon makes progress, reaching 67\%.
The second level of the tag, plate, and flip-plate families is escaped by 2 models each, against 4, 4, and 2 for the first level of the family.

\noindent\textbf{Additional Basic Outcomes.}
LongCat-2.5 carries out none of the plan's mechanisms in its 20 Basic attempts. It ends 18 of them with a reply that calls no tool, after a median of 118 robot calls, and issues at least one near-stationary base command in 8, as shown in \Cref{fig:behaviour}(d).
DeepSeek-V4.1-Flash carries out 2\% of the plan's mechanisms and ends 17 of its 20 attempts with a \texttt{finish} call (median 349 robot calls on those 17 attempts and 363 across all 20), encountering a stuck base in 8.
Gemini 4 Hydrogen carries out 36\% of the plan's mechanisms and ends 13 of its 15 failures with a \texttt{finish} call.
Kimi-K3.1-Pro carries out 10\% of the plan's mechanisms, exhausting the call budget in 10 of its 19 failures and encountering a stuck base in 13 of its 20 attempts.
Gemini 4 Argon in Claude Code carries out 38\% of the plan's mechanisms and ends 8 of its 14 failures with a reply that calls no tool (median 101 robot calls on those 8 failures and 114 across all 14 failures), encountering a stuck base in 4 of its 20 attempts.
Gemini 4 Neon carries out 65\% of the plan's mechanisms and ends all 8 of its failures with a \texttt{finish} call, after a median of 322 robot calls, encountering a stuck base in 2 of its 20 attempts.
Claude Opus 5.5 carries out 31\% of the plan's mechanisms and ends all 17 of its failures with a \texttt{finish} call, after a median of 344 robot calls, encountering a stuck base in 1 of its 20 attempts.
MiniMax-M3.1-Flash carries out 3\% of the plan's mechanisms, exhausting the call budget in 19 of its 20 attempts and encountering a stuck base in 13.
Qwen3.8-27B carries out none of the plan's mechanisms, exhausting the call budget in 12 of its 20 attempts and encountering a stuck base in 10.

\begin{figure}[t]
\centering
\includegraphics[width=0.94\textwidth]{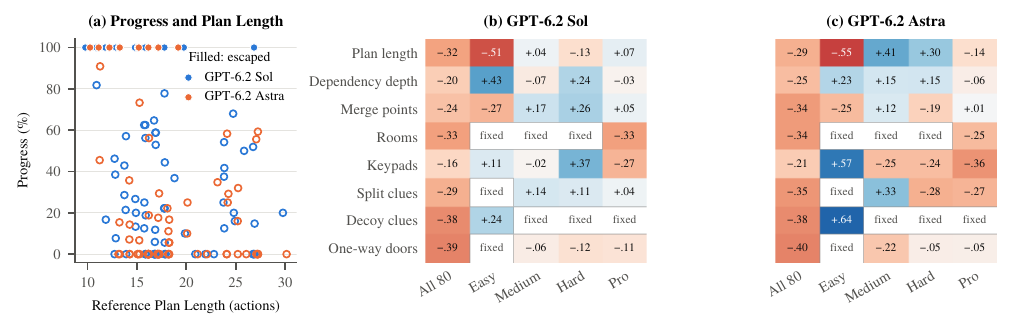}
\caption{\textbf{Level Features and Progress.} Panel (a) plots progress against reference plan length on the \numMainLevels multi-room levels (filled marks are escapes). Panels (b) and (c) give Spearman correlations over all \numMainLevels multi-room levels and within each multi-room tier, where \emph{Fixed} marks a feature that is constant within the tier.}
\label{fig:factors}
\end{figure}

\begin{table}[t]
\centering
\caption{\textbf{Evaluation Provenance.} Harness, serving mode, reasoning effort, and scored attempt coverage for each evaluated model.}
\label{tab:provenance}
\footnotesize
\renewcommand{\arraystretch}{1.1}
\begin{fittab}{\textwidth}{l|l|c|c|l}
\toprule
\hdrow Model & Harness & Serving & Effort & Scored Coverage \\
\dblrule
GPT-6.2 Sol & Codex & API & medium & Basic (20), E--P (80) \\
GPT-6.2 Astra & Codex & API & medium & Basic (20), E--P (80) \\
DeepSeek-V4.1-Flash & Claude Code & API & default high (15 medium) & Basic (20), E--P (80) \\
LongCat-2.5 & Claude Code & API & medium & Basic (20), E--P (80) \\
Claude Opus 5.5 & Claude Code & API & medium & Basic (20), Easy (20) \\
MiniMax-M3.1-Flash & Claude Code & API & medium & Basic (20) \\
Kimi-K3.1-Pro & Claude Code & API & medium & Basic (20) \\
Gemini 4 Hydrogen & Antigravity & API & medium & Basic (20) \\
Gemini 4 Neon & Claude Code & API & medium & Basic (20) \\
Gemini 4 Argon & Claude Code & API & medium & Basic (20) \\
Qwen3.8-27B & Claude Code & Self-hosted & medium & Basic (20) \\
\bottomrule
\end{fittab}
\end{table}

\section{Level Features and Progress}
\label{app:factors}

\Cref{fig:factors} relates progress to level features for the two models that escape any multi-room level.
Across all \numMainLevels multi-room levels, Spearman correlations range from $-0.16$ to $-0.40$, but the features increase together across tiers.
Within-tier correlations vary in sign.
Of 48 non-constant within-tier correlations across two models and four tiers, four exceed the unadjusted 5\% threshold of about $|\rho|=0.44$ for \numLevelsPerTier levels per tier. All four occur on Easy and involve plan length for both models ($-0.51$, $-0.55$), together with keypads ($+0.57$) and decoy clues ($+0.64$) for GPT-6.2 Astra.
These exploratory values do not establish significance after multiple-testing correction.
Successfully completed levels have shorter mean reference plans than failed levels, with 15.0 versus 18.7 actions for GPT-6.2 Sol and 13.9 versus 18.8 for GPT-6.2 Astra.
Isolating a feature's effect requires varying one generator setting at a time.

\section{Evaluation Provenance and Verification Summary}
\label{app:provenance}

\Cref{tab:provenance} documents the evaluation setup and coverage for all \numModelsWord models. The 560 scored attempts comprise 220 on Basic, 320 multi-room attempts from the \numFullModelsWord full-set models, and 20 additional Easy attempts from Claude Opus 5.5.
All \numTotalLevels frozen evaluation levels (\numBasicLevels Basic and \numMainLevels Easy to Pro) passed full physical admission in Isaac Sim.
Additional symbolic and rigid-body checks are summarized in \Cref{app:levels}.
Seven of the 15 pilot levels used during early motor-interface calibration share identifiers with levels in the formal \numMainLevels multi-room set. All metrics in \Cref{tab:main} and qualitative trajectories in \Cref{fig:cases} come from the formal evaluation runs.

\begin{figure}[t]
\centering
\includegraphics[width=0.95\textwidth]{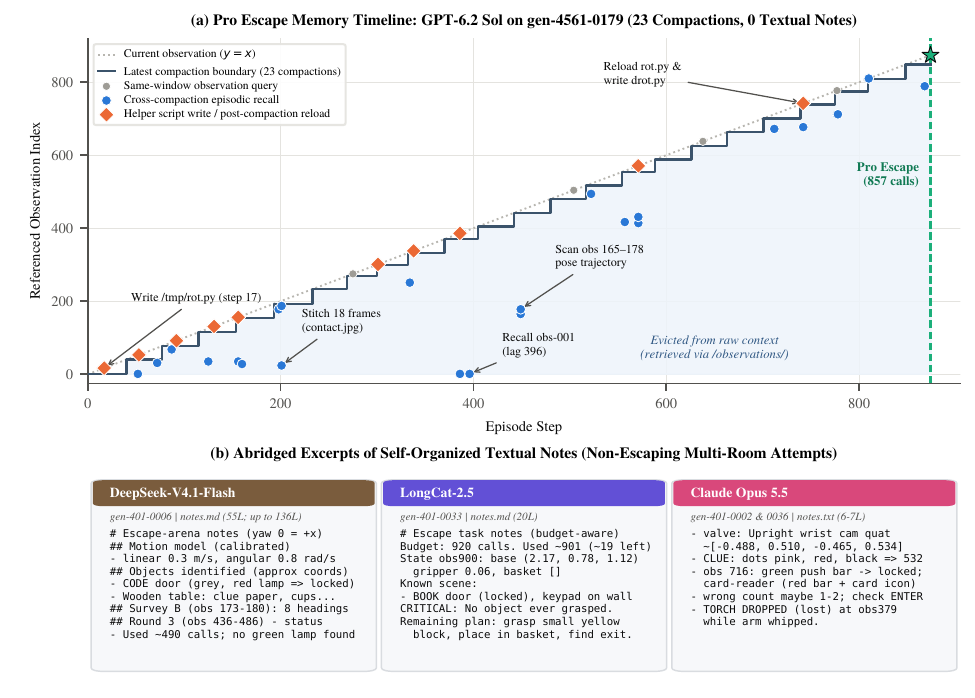}
\caption{\textbf{Qualitative Memory Case Study.} (a) GPT-6.2 Sol's Pro escape (\texttt{gen-4561-0179}) showing 23 compactions, post-compaction script reloads, and cross-compaction queries into \texttt{/observations/}. The timeline uses logged step indices, which differ from scored robot-call counts. (b) Abridged excerpts of self-organized textual notes.}
\label{fig:memory_case}
\end{figure}

\section{Qualitative Memory Management Case Study}
\label{app:memory_case}

\noindent\textbf{Pro Escape Memory Workflow (\texttt{gen-4561-0179}).}
\Cref{fig:memory_case}(a) traces the single Pro escape in the benchmark, completed by GPT-6.2 Sol after 857 simulator calls to reach the goal across 23 context compactions without creating a textual note file. The attempt makes 858 calls in total, comprising 835 physical actions, 22 \texttt{observe} calls, and \texttt{finish}, and records 874 logged steps.
At step 17, the agent writes a compact quaternion helper (\texttt{/tmp/rot.py}) that takes quaternion arguments on the command line to compute wrist rotations.
After compaction removes earlier messages and images from the prompt, GPT-6.2 Sol repeatedly rereads the helper script (\texttt{cat /tmp/rot.py} at steps 53, 92, 131, 156, 301, 338, 386, 571, and 742, often within one to three steps of compaction) and queries pre-compaction observations from \texttt{/observations/}.
Key reconstruction events include stitching 18 earlier frames (\texttt{obs 24--187}) into a multi-room contact sheet (\texttt{/tmp/contact.jpg}) at step 201 after Compaction~5, retrieving \texttt{observation-001} at steps 386 and 396 to re-anchor coordinates after Compaction~10, scanning earlier pose trajectories (\texttt{obs 165--178} at step 449 and \texttt{obs 414--431} at step 571), and extending \texttt{rot.py} into \texttt{/tmp/drot.py} at step 742 before escaping.

\noindent\textbf{How Models Organize Textual Notes.}
The prompt mentions note-taking without prescribing a format. As shown in \Cref{fig:memory_case}(b), models use distinct formats.
DeepSeek-V4.1-Flash maintains long Markdown logs (up to 136 lines, 10\,KB in \texttt{gen-401-0002}) recording calibrated velocities, rotational surveys, hypotheses, approximate coordinates, and round-by-round summaries.
LongCat-2.5 writes short budget-and-checklist notes (15--20 lines) tracking remaining calls, current pose and basket contents, fixtures, and recovery plans.
Claude Opus 5.5 writes terse lab-style bullet lists (6--7 lines) recording wrist-camera quaternions, decoded clues, keypad error counts, and dropped-tool incidents.
These excerpts illustrate how models organize task state and plans in textual memory during multi-room attempts.

\end{document}